\pdfoutput=1
\documentclass{article}
\PassOptionsToPackage{numbers}{natbib}
\usepackage{preprint}
\usepackage[T1]{fontenc}
\usepackage[utf8]{inputenc}
\usepackage{amsmath,amssymb}
\usepackage{graphicx,booktabs}
\usepackage{microtype}
\usepackage{xcolor}
\usepackage{xspace}
\usepackage{tikz}
\usepackage{enumitem}
\usepackage{wrapfig}
\usepackage{subcaption}
\usepackage{tabularx}
\usepackage{multirow}
\usepackage{makecell}
\usepackage{adjustbox}
\usetikzlibrary{arrows.meta,positioning}
\usepackage{hyperref}
\usepackage[capitalise]{cleveref}
\usepackage{placeins}
\usepackage{doi}

\makeatletter
\AddToHook{cmd/appendix/before}{%
  \def\cref@section@alias{appendix}%
  \def\cref@subsection@alias{appendix}%
  \def\cref@subsubsection@alias{appendix}%
}
\makeatother

\crefname{appendix}{Appx.}{Apps.}
\crefname{section}{Sec.}{Secs.}
\Crefname{table}{Table}{Tables}
\Crefname{section}{Section}{Sections}
\crefname{table}{Tab.}{Tabs.}

\usepackage{pifont}
\def\cmark{\ding{51}}
\def\xmark{\ding{55}}
\definecolor{vlightgray}{gray}{0.87}

\definecolor{correct}{HTML}{188038}
\def\correctmark{{\color{correct}\cmark{}}}
\def\correctloss{{\color{correct}\cmark{}}}
\definecolor{incorrect}{HTML}{D9534F}
\def\incorrectmark{{\color{incorrect}\xmark{}}}
\def\incorrectloss{{\color{incorrect}\textbf{\texttimes{}}}}

\newcommand{\aper}{\operatorname{aper}}
\newcommand{\ext}{\operatorname{ext}}

\newcommand{\elcl}{EL+CL\xspace}
\newcommand{\oursbasic}{SEL\xspace}
\newcommand{\oursfull}{SSEL\xspace}
\newcommand{\ours}{SSEL\xspace}
\newcommand{\ourslong}{structured stacked entailment loss\xspace}

\newcolumntype{Y}{>{\centering\arraybackslash}X}

\newcommand{\best}[1]{\textbf{#1}}
\newcommand{\runnerup}[1]{#1}
\newcommand{\second}[1]{\runnerup{#1}}
\newcommand{\runnerupp}[1]{\underline{#1}}

\newcommand{\mypara}[1]{\textbf{#1}}

\title{Hierarchical Embedding of DNA Barcode Taxonomy with Hyperbolic Entailment Cones}

\author{
\textbf{ZeMing~Gong}$^1$\quad
\textbf{Austin~T.~Wang}$^1$\quad
\textbf{Chuanqi~Tang}$^1$\quad
\textbf{Graham~W.~Taylor}$^{2,3}$\quad
\\[0.05em]
\textbf{Angel~X.~Chang}$^{1,4}$\quad
\textbf{Joakim~Bruslund~Haurum}$^{5,6}$\quad
\textbf{Scott~C.~Lowe}$^{3}$
\\[0.25em]
$^1$Simon Fraser University\quad
$^2$University of Guelph\quad
\\[0.05em]
$^3$Vector Institute\quad
$^4$Alberta Machine Intelligence Institute (Amii)\quad
\\[0.05em]
$^5$University of Southern Denmark\quad
$^6$Pioneer Centre for Artificial Intelligence
\\[0.25em]
Project page: \url{https://bioscan-ml.org/ssel/}
}

\date{}

\begin{document}
\maketitle
\begin{abstract}
DNA barcodes are widely used to assign specimens to taxa, but existing barcode encoders learn embeddings that do not reflect the taxonomic hierarchy.
We embed taxonomic labels and DNA barcodes in a shared hyperbolic space in which each taxon's entailment cone lies inside its parent's cone and does not overlap its siblings' cones.
Unlike methods that classify barcodes by matching them against a labelled reference library of exemplar samples, our method can be deployed on barcodes of species not seen during training.
Samples are detected as unseen if they lie outside all learnt species cones (84.62\% recall), whilst also classifying them at genus level (73.09\% accuracy) and higher ranks via nearest-label retrieval.
Compared with stacked entailment loss (SEL), our method keeps almost all species cones fully inside their genus cones (99.98\% vs.\ 22.29\% for SEL) and SEL detects no unseen species.
Relative to an entailment and contrastive baseline adapted from MERU, which does not maintain hierarchical structure between label embeddings from different ranks, our method preserves the hierarchy while flagging far fewer seen-species samples as unseen (8.80\% vs.\ 27.34\%) at a similar recall.
\end{abstract}

\section{Introduction}
\label{sec:introduction}
Specimen identification is an essential step for monitoring and mitigating biodiversity loss, requiring accurate taxonomic classification of organisms across diverse ecosystems.
DNA barcodes~\citep{hebert2003biological,braukmann2019metabarcoding} provide an objective way to classify specimens to known taxa or identify them as novel to science.

Existing DNA encoders
learn DNA embeddings using masked token prediction during pretraining
\citep{arias2023barcodebert, Gao2025_BarcodeMambaPlus, ji2021dnabert, safari2025barcodemae},
which does not include any taxonomic structure in the objective function.
CLIBD~\citep{gong2024clibd} uses multimodal contrastive learning to build its embedding space, but the resulting embeddings only somewhat cluster within each taxonomic level.
In both paradigms, new embeddings can be queried against a reference set to match known species.
The reference set can be extended after training to provide coverage to newly annotated species, yet since a species which has \textit{never} been seen before can not have a reference exemplar, these models do not provide a way to detect novel species.

Motivated by work on hierarchical embeddings~\citep{ganea2018entailmentcones,desai2023hyperbolic}, \citet{gong2025hyperbolic} proposed a stacked entailment loss (SEL) to learn a structured space in which to embed taxonomic labels, DNA barcodes, and images.
In SEL, entailment losses are introduced to place embeddings of a child taxon within the \textit{entailment cone} of its parent taxon.  Similarly, DNA embeddings are placed within the cone for the deepest available
taxonomic level matching their label, and image embeddings within the cone of the matching DNA embedding.
In theory, a query DNA barcode or image sample can then be classified based on which taxonomic cones its embedding falls into.
However, we find the model of \citet{gong2025hyperbolic} does not have the claimed properties---child cones overlap and are not properly nested within their parent cones, yielding ambiguous and invalid predictions.

Here, we study how to build an embedding structure of taxa (classes) and DNA barcodes (individual specimens) where cones are nested correctly to facilitate robust downstream inference.
To tackle this problem, we extend SEL by introducing additional structural constraints to prevent overlapping cones (\cref{fig:structural_losses}).
We show that our \ourslong (\ours) can maintain significantly better parent-child relationships between labels during training and reduce cone overlap at the same taxonomic rank, while improving DNA-to-label retrieval accuracy.
Our contributions are as follows:
\begin{itemize}[leftmargin=*,topsep=0pt,itemsep=0pt,partopsep=1pt,parsep=1pt]
    \item We propose a new direct placement method
    to initialize class embeddings to respect known taxonomic structure, and a new set of loss objectives for SEL to better maintain that structure within the embedding space and learn a mapping of DNA barcode embeddings to the taxonomy.
    \item We experimentally demonstrate these structural losses improve taxonomic representations, greatly reduce cone overlap, and improve DNA-to-label retrieval accuracy (98.1\% seen species retrieval).
    \item We demonstrate the efficacy of our method for unseen (open world) species detection (84.6\% unseen species recall; 8.8\% false positive rate).
\end{itemize}

\section{Creating a structured taxonomic embedding space}
\label{sec:method}

\begin{figure}[t]
\centering
\includegraphics[width=\linewidth]{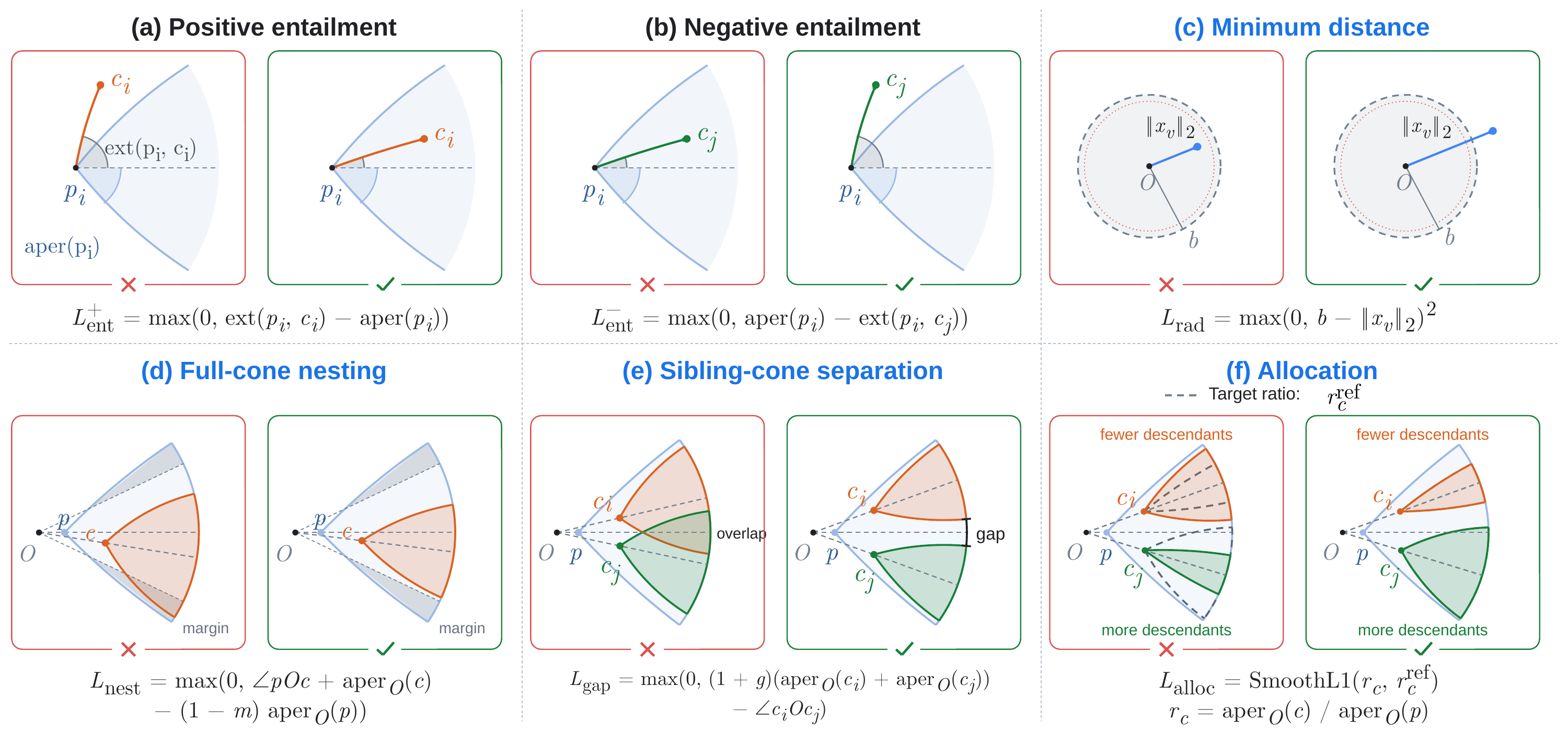}
\caption{We use six losses to constrain the taxonomic embeddings.
Panels show a violation (\incorrectloss{}) and desired configuration (\correctloss{}) between parent cone (blue) and child nodes and cones (orange/green). (a)~Positive entailment to place child $c_i$ into correct parent $p_i$'s cone. (b)~Negative entailment to push child $c_j$ out of incorrect parent $p_i$'s cone. (c)~Labels kept away from the origin. (d)~Child cones nested within their parent's cone with a relative margin (gray band, enlarged for visibility). (e)~Non-overlapping sibling cones. (f)~Child cone sizes maintained relative to their parents
using $r_c^{\mathrm{ref}}$,
a target
based on the number of terminal descendants.
}
\label{fig:structural_losses}
\end{figure}

SEL \citep{gong2025hyperbolic} uses hyperbolic entailment cones~\citep{desai2023hyperbolic,ganea2018entailmentcones} to represent relationships between taxonomic ranks.
Each label's embedding has a cone extending away from the origin.
The distance of the cone apex, $x$, from the origin determines the cone's ``half-opening'' angle, $\aper(x)$: the further the embedding is from the origin, the narrower the cone (\cref{fig:cone_angles_x}; more details in \cref{app:ssel-details}).
SEL uses positive and negative entailment losses to encourage finer-grained labels' embeddings to lie inside the entailment cone of their parent label (\cref{fig:structural_losses}a--b).
For each sample, the DNA barcode embedding is encouraged to lie inside the cone of its \emph{deepest} available label: it is common for specimens to only have a coarse label.\looseness=-1

\textbf{Why SEL is insufficient.}
Entailment losses position the apex of child cones within their parent cones.
However, the losses do not require the embeddings to stay sufficiently far from the origin, a condition needed for the transitivity of nested cones~\cite{ganea2018entailmentcones}.
They therefore do not ensure that the entire child cone lies inside its parent cone (yielding invalid taxonomic structure).
Entailment losses also do not ensure sibling cones are separated (yielding ambiguous labels when a sample is inside multiple cones of the same rank).
Furthermore, SEL does not directly control the opening angles of cones, resulting in some cones with many descendants being too small.
These issues reduce the quality of the embeddings and the ability to deploy these cones directly for classification.

\textbf{Structured SEL (SSEL).} In addition to the positive and negative entailment losses of SEL (\cref{fig:structural_losses}a--b), we add a minimum-distance constraint and three structural losses (nesting, separation, allocation), described below.
To facilitate this, we define the half-aperture at the origin, $\aper_O(x)$, as the half-aperture of this containing cone (see \cref{fig:cone_angles_O}).
For training, we model the minimum-distance constraint as a squared hinge loss, the other inequality constraints as hinge losses, and the equality constraint (for allocation) as a SmoothL1 loss:
\begin{itemize}[leftmargin=*,topsep=0pt,itemsep=0pt,partopsep=1pt,parsep=1pt]
\item \textbf{minimum distance threshold} (\cref{fig:structural_losses}c) to prevent extremely large apertures and keep label embeddings far enough from the origin for the transitivity guarantee, we want each taxa embedding $x$ to be positioned at least a minimum distance $b$ away from the origin: $b \le \|x\|_2$.
\item \textbf{full-cone nesting} (\cref{fig:structural_losses}d):
when both embeddings satisfy the minimum distance, a child embedding inside its parent cone already implies that the entire child cone lies inside it~\citep{ganea2018entailmentcones}. The nesting loss additionally keeps the child cone a relative margin $m=0.05$ inside the parent cone boundary: $\angle pOc + \aper_{O}(c) \le (1-m)\aper_{O}(p)$.
\item \textbf{sibling-cone separation} (\cref{fig:structural_losses}e): sibling cones $c_i$ and $c_j$ should not overlap, with a relative minimum gap of $g=0.05$ between them: $(1+g)\left( \aper_{O}(c_i) +\aper_{O}(c_j) \right) \le \angle c_iOc_j $.
\item \textbf{allocation} (\cref{fig:structural_losses}f): cones with more descendants need a larger aperture than cones with fewer descendants:
$\aper_O(c_i)/\aper_O(c_j)=(n_i/n_j)^{1/4}$,
where $n_i$ and $n_j$ are the numbers of terminal descendants
of $c_i$ and $c_j$, respectively (minimum of 1).
\end{itemize}
The loss weights and other training settings are provided
in \cref{app:training}.

\mypara{Constructing the structured embedding space.}
We allocate each taxon its own learnable embedding vector, initialized by \textit{direct placement} based on the known taxonomy instead of at random (see \cref{app:structure}).
We use a pretrained BarcodeBERT model~\citep{arias2023barcodebert} with a learnable MLP projection to create DNA embeddings within our structured taxonomic space.
We then train the DNA projection and label embeddings \textit{jointly} using DNA-label entailment losses together with the six taxonomy-structure losses (above) as weighted terms.
Label embeddings can thus move toward the DNA embeddings of their specimens, and the structure losses keep the hierarchy intact.
During training, we compute losses over all seen taxonomy labels (see \cref{app:ssel-details}), and DNA-label entailment loss is computed for all available taxonomic ranks (see
\cref{app:joint-dna-taxonomy-training}).

\section{Experiments}
\label{sec:experiments}

We conduct experiments on BIOSCAN-5M~\citep{gharaee2024bioscan5m} comparing our proposed \textbf{\ours}
against simpler baselines: entailment loss (\textbf{EL}), which uses positive and negative DNA-label entailment, and stacked entailment loss (\textbf{\oursbasic}), which adds label-label entailment between adjacent ranks (\cref{tab:method_loss_components}).
We also compare with \textbf{\elcl}, a baseline that adapts MERU~\citep{desai2023hyperbolic} to DNA barcodes and taxonomic labels. It combines DNA--label contrastive loss (CL) with positive-only DNA--label entailment loss (EL).  We use a weight of 0.2 for the entailment loss, as in MERU.
\Cref{app:related} specifies how it differs from the original MERU and from EL+CL of \citet{gong2025hyperbolic}.

We evaluate these variants in terms of how well structured the taxonomic embedding space is (\cref{s:result-structure}), DNA classification in the closed-world setting (\cref{s:result-classification}), and novel species detection in the open-world setting (\cref{s:result-novelty}).

\mypara{Dataset.}
We use BIOSCAN-5M~\citep{gharaee2024bioscan5m} to train and evaluate our model.
DNA sequences are labelled taxonomically from order to species, but training set annotations are incomplete---only 7\% labelled to species.
During training, we use all training samples and skip entailment losses between DNA barcodes and missing labels.
The evaluation dataset is entirely labelled to species level, split into species seen during training and novel species unseen during training (but whose genus was seen).

\begin{table}[t]
\centering
\small
\setlength{\tabcolsep}{3pt}
\caption {Comparison of loss terms for EL, \oursbasic, \elcl and \oursfull.
Note that both positive and negative entailment losses are included in both DNA--label and label--label entailment.
\elcl uses only the positive DNA--label entailment loss ($^\dagger$).
}
\label{tab:method_loss_components}
\begin{tabular}{lccccccc}
\toprule
& \multirow[b]{2}{*}{\makecell{DNA--label\\entailment}}
& \multirow[b]{2}{*}{\makecell{DNA--label\\contrastive}}
& \multirow[b]{2}{*}{\makecell{label--label\\entailment}}
& \multirow[b]{2}{*}{\makecell{minimum\\distance}}
& & sibling-cone & \\
\cmidrule(lr){6-8}
Method & & & &
& nesting
& separation
& allocation \\
\midrule
EL         & \correctmark & \incorrectmark & \incorrectmark & \incorrectmark & \incorrectmark & \incorrectmark & \incorrectmark \\
\oursbasic & \correctmark & \incorrectmark & \correctmark   & \incorrectmark & \incorrectmark & \incorrectmark & \incorrectmark \\
\elcl  & \correctmark$^\dagger$ & \correctmark & \incorrectmark & \incorrectmark & \incorrectmark & \incorrectmark & \incorrectmark \\
\oursfull  & \correctmark & \incorrectmark & \correctmark   & \correctmark   & \correctmark   & \correctmark   & \correctmark   \\
\bottomrule
\end{tabular}
\end{table}

\begin{table}[t]
\centering
\small
\setlength{\tabcolsep}{3pt}
\caption{Label structure metrics (\%) on BIOSCAN-5M. In-cone: how many children fall into the correct parent cone. Full: how many child cones lie entirely inside the correct parent cone. Wrong: how many children fall in at least one wrong parent cone. Overlap: labels whose cones overlap with at least one other cone at the same taxonomic rank.
No \elcl child label lies inside any parent cone, so its wrong rate is trivially 0 and thus is not marked as best.
}
\begin{adjustbox}{max width=\linewidth}
\begin{tabular}{@{}l*{12}{r}@{}}
\toprule
& \multicolumn{4}{c}{Order $\ni$ Family}
& \multicolumn{4}{c}{Family $\ni$ Genus}
& \multicolumn{4}{c}{Genus $\ni$ Species} \\
\cmidrule(lr){2-5}
\cmidrule(lr){6-9}
\cmidrule(lr){10-13}
Method
& In-Cone$\uparrow$ & Full$\uparrow$ & Wrong$\downarrow$ & Overlap$\downarrow$
& In-Cone$\uparrow$ & Full$\uparrow$ & Wrong$\downarrow$ & Overlap$\downarrow$
& In-Cone$\uparrow$ & Full$\uparrow$ & Wrong$\downarrow$ & Overlap$\downarrow$ \\
\midrule
EL
& 1.08 & 0.65 & \best{0.00} & \second{100.00}
& 0.00 & 0.00 & \best{0.00} & \second{100.00}
& 0.96 & 0.00 & \second{2.09} & \second{100.00} \\
\oursbasic
& \second{99.89} & \second{3.23} & \best{0.00} & \second{100.00}
& \second{99.09} & \second{7.64} & \second{0.13} & \second{100.00}
& \second{97.36} & \second{22.29} & 8.95 & \second{100.00} \\
\elcl
& 0.00 & 0.00 & 0.00 & \second{100.00}
& 0.00 & 0.00 & 0.00 & \second{100.00}
& 0.00 & 0.00 & 0.00 & \second{100.00} \\
\oursfull
& \best{100.00} & \best{100.00} & \best{0.00} & \best{0.00}
& \best{99.99} & \best{99.99} & \best{0.00} & \best{3.24}
& \best{99.98} & \best{99.98} & \best{0.38} & \best{2.61} \\
\bottomrule
\end{tabular}%
\label{tab:label_structure}
\end{adjustbox}
\end{table}

\begin{table}[t]
\centering
\small
\caption{Classification and novel-species detection (\%) for DNA barcodes in BIOSCAN-5M test splits. Order--Species: top-1 accuracy by nearest parent cone apex (angular distance), or by nearest label in Lorentzian distance for \elcl, as in MERU.
\textit{Kept}: out-of-all-cones novel species detector's true-negative rate (TNR).
\textit{Novel}: out-of-all-cones novel species detector's true-positive rate (TPR).
\textit{H}: harmonic mean of \textit{Kept} and \textit{Novel}.
}
\label{tab:dna_performance}
\label{tab:dna_to_label_accuracy}
\begin{tabular}{l rrrrr rrrr r}
\toprule
& \multicolumn{5}{c}{Seen species} & \multicolumn{4}{c}{Unseen species} & \\
\cmidrule(lr){2-6}\cmidrule(lr){7-10}
Method & Order & Family & Genus & Species & \textit{Kept} & Order & Family & Genus & \textit{Novel} & \textit{H} \\
\midrule
EL
& 0.07 & 0.62 & 0.06 & 0.06 & \best{100.00} & 0.00 & 0.15 & 0.32 & 0.00 & 0.00 \\
\oursbasic
& 0.00 & 0.00 & 0.00 & 0.01 & \best{100.00} & 0.00 & 0.00 & 0.00 & 0.00 & 0.00 \\
\elcl
& \best{99.99} & \second{99.61} & \best{98.07} & \second{96.61} & 72.66 & \best{100.00} & \best{98.90} & \best{80.22} & \best{84.73} & \second{78.23} \\
\oursfull  & \second{99.97}   & \best{99.78}   & \second{97.17}   & \best{98.07}  & 91.20         & \best{100.00}  & \second{97.39}   & \second{73.09}   & \second{84.62} & \best{87.79} \\
\bottomrule
\end{tabular}
\end{table}

\mypara{Training details.}
We train for 15 ep. with batch size 800, AdamW~\citep{loshchilov2019decoupled}, and a one-cycle learning schedule \citep{Leslie2018disciplined}.
All four methods in the main comparison use 768-dimensional embeddings. EL, \oursbasic and \oursfull are initialized with the same direct placement, while \elcl starts from randomly initialized label embeddings.
See \cref{app:training} for details.

\subsection{Taxonomic label embedding structure}
\label{s:result-structure}

To evaluate the taxonomic label structure, we consider parent-child taxa embeddings at each rank and report the percentage of child label embeddings inside their parent's cone ({in-cone rate}), whose entire cone lies inside their parent's cone ({full-cone rate}), that lie inside at least one incorrect cone from their parent's rank ({wrong-cone rate}), and whose cones overlap with at least one other cone at the same taxonomic rank ({overlap rate}).
We find (\cref{tab:label_structure}) that---with the same direct placement initialization---EL fails to maintain the label structure, resulting in in-cone rates below 1.1\% across all three parent--child groups. \oursbasic maintains higher parent--child in-cone rates, but most of its child cones extend outside their parent cones (full-cone rates of 3.23--22.29\%), and it still has high overlap across ranks.
\elcl, which has no label--label loss and starts from random label embeddings, does not place any child label inside its parent cone (0\% in-cone rate for all three groups), and every one of its cones overlaps with another cone at the same rank.
Adding the minimum-distance, nesting, separation, and allocation losses, \oursfull maintains near-perfect parent-child nesting and reduces species-rank cone overlap from 100\% to 2.61\%.
For additional analysis, see \cref{app:additional_structure}.

\subsection{Taxonomic classification of DNA embeddings}
\label{s:result-classification}

Our structured embedding space can taxonomically classify DNA barcodes based on which cones their embedding lies in.
However, this leads to ambiguity when the cones are poorly structured (EL and \oursbasic).
For the closed-world scenario, we take forced-choice top-1 predictions as the closest taxonomic label embedding for a given rank to the DNA embedding $y$ based on minimum  exterior angle, $\ext(x,y)$ (see \cref{fig:cone_angles}). For \elcl, we follow MERU and take the label embedding with the smallest Lorentzian distance.
Both EL and \oursbasic achieve very low retrieval accuracy across all taxonomic ranks (\cref{tab:dna_to_label_accuracy}).
\oursfull{} and \elcl reach similar accuracy at most ranks (e.g., 98.07\% vs.\ 96.61\% for seen species), although \elcl is higher for unseen-species genus (80.22\% vs.\ 73.09\%).

\subsection{Novel species detection}
\label{s:result-novelty}

Our structured representation space can identify a sample as a member of a \emph{novel species} unseen during training if its DNA embedding lies outside all seen-species entailment cones.
All four methods, including \elcl, use this same cone check: a DNA embedding $y$ is flagged as novel when $\ext(x, y) > \aper(x)$ for every training-seen species label $x$, with no tuned threshold.
\elcl uses Lorentzian distance only for nearest-label classification (\cref{s:result-classification}), not for novel-species detection.
Baseline methods (EL and \oursbasic) are unable to do this since their species cones are too wide---all DNA embeddings lie within at least one entailment cone of a seen species.
In contrast, \oursfull is able to detect novel species with a true-positive rate of 84.62\% (\cref{tab:dna_to_label_accuracy}).
\elcl detects novel species at an almost identical rate (84.73\%), but it also flags 27.34\% of seen-species samples as novel, compared with 8.80\% for \oursfull.
See \cref{app:additional-novelty-detector} for further analysis.

\subsection{Ablations and additional experiments}
We examine whether direct placement improves performance
and whether jointly training label embeddings is more
effective than keeping them fixed.
We compare \oursfull with two variants: applying random label initialization rather than direct placement at the beginning of training, and direct placement with frozen label embeddings, training only the DNA branch.
Direct placement with joint training gives higher seen-species accuracy and fewer seen samples incorrectly flagged as unseen than either variant.
Details and results are provided in \cref{app:training_strategies}.

We also explore the effect of individual changes in the losses added to move from \oursbasic to \oursfull, and find the minimum distance and sibling-cone separation components are the most impactful (\cref{app:single_loss_ablation}).
The variant with both components gives higher seen-species accuracy than \oursfull (98.64\% vs.\ 98.07\%), detects more unseen-species samples (86.07\% vs.\ 84.62\%) and has lower species-rank overlap (0.82\% vs.\ 2.61\%).
In contrast, \oursfull keeps more species label embeddings inside their correct genus cones (99.98\% vs.\ 93.53\%).

\section{Conclusion}
\label{sec:conclusion}

On BIOSCAN-5M, adding minimum-distance, nesting, separation, and allocation losses to \oursbasic keeps the label hierarchy nearly intact through training, reduces species-rank cone overlap from 100\% to 2.61\%, and raises seen-species top-1 accuracy to 98.07\%. The resulting species cones are narrow enough that an embedding falling outside all of them flags 84.62\% of unseen-species samples, with 91.20\% seen-species recall.
The \elcl baseline reaches similar nearest-label accuracy, slightly higher for unseen species, but its label embeddings keep no parent--child structure, and at the same unseen-species detection rate it flags 27.34\% of seen-species samples as novel, compared with 8.80\% for \oursfull.
All unseen test species belong to genera seen during training.

This preliminary study focuses on correctly structuring embeddings of DNA barcodes and taxonomic labels.
We leave extending this to other domains, such as images, for future work.

\begin{ack}
This work was supported by the Government of Canada's New Frontiers in Research Fund (NFRF) [NFRFT-2020-00073] and the Canada CIFAR AI Chairs Program.
This research was enabled in part by support provided by the Digital Research Alliance of Canada (alliancecan.ca).
\end{ack}

\clearpage
\bibliographystyle{plainnat}
\bibliography{references}
\clearpage
\appendix
\section*{Appendices}
We provide further discussion of how our setting differs from MERU and SEL, including how our \elcl baseline differs from MERU and from EL+CL of \citet{gong2025hyperbolic} (\cref{app:related})
and additional details of SSEL, including joint DNA--taxonomy training and the structural losses (\cref{app:ssel-details}).
We describe how we place the taxonomy label embeddings before training
(\cref{app:structure}) and give the architecture and training settings
(\cref{app:training}).
In \cref{app:additional_experiments}, we report additional results: DNA-to-label cone checks for seen and unseen samples,
the novelty detector, alternative training strategies (without direct placement, or with frozen label embeddings), and adding each structural loss
to \oursbasic individually.

\section{Further discussion of related work}
\label{app:related}

\textbf{MERU}~\citep{desai2023hyperbolic} learns image and text representations in hyperbolic space from paired data to capture hierarchical relationships between concepts, text and image. In their setting, one image can match multiple text descriptions. However, in our task with taxonomic labels, classes at the same taxonomic rank are mutually exclusive. Moreover, MERU implicitly learns hierarchical relationships from data, but in our task, the hierarchical relationship between taxonomic labels is given. We hope to use this explicit hierarchy to organize label embeddings so that each child cone lies entirely within its parent cone and sibling cones remain separated.

We include two baselines based on the entailment and contrastive loss used in MERU: EL and EL+CL.  EL keeps only MERU's entailment loss, applied between DNA and labels at all four ranks without the contrastive loss, and adds a negative entailment loss that pushes DNA embeddings out of incorrect label cones. Our \elcl baseline keeps both of MERU's losses (\cref{tab:meru_differences}).
\begin{table}[htbp]
\centering
\small
\caption{Differences between our \elcl baseline, EL+CL of \citet{gong2025hyperbolic}, and MERU~\citep{desai2023hyperbolic}.
All three use a contrastive loss plus 0.2 times a positive-only entailment loss, negative Lorentzian distance as the similarity, a learnable temperature and a learnable curvature.
Training settings of \elcl follow the other methods (\cref{app:training}).}
\label{tab:meru_differences}
\setlength{\tabcolsep}{4pt}
\begin{tabular}{@{}>{\raggedright\arraybackslash}p{0.19\linewidth}*{3}{>{\raggedright\arraybackslash}p{0.25\linewidth}}@{}}
\toprule
& \elcl (ours) & EL+CL~\citep{gong2025hyperbolic} & MERU \\
\midrule
Data & BIOSCAN-5M & BIOSCAN-1M & image--caption pairs \\
Contrastive pairs & DNA $\leftrightarrow$ labels at four ranks & image, DNA and text, all pairs & image $\leftrightarrow$ caption \\
Entailment pairs & label $\to$ DNA at four ranks & text $\to$ image, text $\to$ DNA & caption $\to$ image \\
Label / text encoder & label embedding table & BERT-small on the full taxonomy text & text Transformer \\
Sample encoder & pretrained BarcodeBERT + MLP & pretrained ViT and BarcodeBERT & ViT, from scratch \\
Label initialization & random & -- & -- \\
Contrastive positives & all DNA with the same label & the paired sample & the paired sample \\
Contrastive negatives & other labels in the batch (all GPUs, each label once) & other samples in the batch (all GPUs) & other captions in the batch \\
Prediction & nearest label (Lorentzian distance) & nearest retrieved sample & nearest caption (Lorentzian distance) \\
\bottomrule
\end{tabular}
\end{table}

\textbf{SEL}~\citep{gong2025hyperbolic} learns a shared hyperbolic space for taxonomic labels, DNA barcodes, and images using entailment losses.
It computes label-to-label losses over labels in each minibatch and supervises DNA embeddings using the deepest available label.
In this work, we focus on DNA barcodes and taxonomic labels.
To reduce confounding factors, we use an embedding table for the taxa embeddings vs fine-tuning a pretrained BERT-Small model for the taxa embeddings.
\Cref{tab:sel_differences} lists the key differences between our \oursbasic baseline and SEL from \citet{gong2025hyperbolic}.
\begin{table}[htbp]
\centering
\small
\caption{Differences between our \oursbasic baseline and SEL of \citet{gong2025hyperbolic}.
Both use positive and negative entailment losses between labels at adjacent ranks and between DNA and labels.}
\label{tab:sel_differences}
\setlength{\tabcolsep}{4pt}
\begin{tabular}{@{}>{\raggedright\arraybackslash}p{0.22\linewidth}*{2}{>{\raggedright\arraybackslash}p{0.36\linewidth}}@{}}
\toprule
& \oursbasic (ours) & SEL~\citep{gong2025hyperbolic} \\
\midrule
Data & BIOSCAN-5M & BIOSCAN-1M \\
Modalities & DNA, labels & images, DNA, labels \\
Label encoder & label embedding table & pretrained BERT-Small on each label name, fine-tuned \\
Label initialization & direct placement & from BERT-Small \\
Label--label pairs & all parent--child pairs among training-seen labels & parent--child pairs among labels in the batch \\
DNA--label pairs & DNA with its label at each of the four ranks & DNA with its deepest available label \\
Negative labels for DNA & all other training-seen labels at the same rank & deepest labels of the other samples in the batch \\
Image losses & -- & deepest label $\to$ image, DNA $\to$ image \\
\bottomrule
\end{tabular}
\end{table}

\section{SSEL methodology details}
\label{app:ssel-details}

\paragraph{Joint DNA--taxonomy training.}
\label{app:joint-dna-taxonomy-training}
After direct placement, we jointly train the DNA encoder and the label embeddings. We apply DNA-label entailment losses to encourage DNA embeddings to lie inside the correct label entailment cones, while using the taxonomy-structure loss to maintain the label embeddings' structure.
At each rank $t\in T=\{\text{order},\text{family},\text{genus},\text{species}\}$, we compare a DNA embedding with the embeddings of all labels observed in training at that rank.
We encourage the DNA embedding to lie inside its correct label's cone and outside the cones of other labels at that rank.
Its correct label forms the positive pair, while all other labels at the same rank form negative pairs.
We apply the DNA--label entailment loss at all four taxonomic ranks from the start of training.
DNA barcodes without an annotation at a given rank are excluded from that rank's loss.
The positive and negative mean losses receive equal weight within each rank.
Let $T_{\text{valid}}\subseteq T$ contain the ranks with annotated queries in the current minibatch.
We average the losses over $T_{\text{valid}}$:
\begin{equation}
\begin{aligned}
L_{\text{SEL-inter}}&=\frac{1}{|T_{\text{valid}}|}\sum_{t\in T_{\text{valid}}}
\left(\frac12 L_{\text{DNA},t}^{+}+\frac12 L_{\text{DNA},t}^{-}\right),&&
L_{\text{SEL}}=L_{\text{tax-struct}}+L_{\text{SEL-inter}}.
\end{aligned}
\end{equation}

\paragraph{Losses to preserve the taxonomy during training.}
\label{app:losses}
To ensure that the taxonomy is retained during training, we use a combined taxonomy-structure loss of the positive and negative entailment losses ($L_{\text{ent}}^{+}$ and $L_{\text{ent}}^{-}$), the minimum distance ($L_\text{rad}$), the nesting loss ($L_\text{nest}$), the separation loss ($L_\text{gap}$) and the allocation loss ($L_\text{alloc}$):
\begin{equation}
\begin{aligned}
L_{\text{tax-struct}}={}&
\lambda_{\text{ent}}^{+}\,L_{\text{ent}}^{+}
+\lambda_{\text{ent}}^{-}\,L_{\text{ent}}^{-}
+\lambda_{\text{rad}}\,L_{\text{rad}}
+\lambda_{\text{nest}}\,L_{\text{nest}}
+\lambda_{\text{gap}}\,L_{\text{gap}}
+\lambda_{\text{alloc}}\,L_{\text{alloc}}.
\end{aligned}
\label{eq:structure}
\end{equation}
All six losses are computed over the training-seen taxonomy labels at every optimizer step, which is different from previous SEL~\citep{gong2025hyperbolic}, which computes label-to-label entailment losses only for labels present in each minibatch.
Details for the loss definitions and training architecture are provided in \cref{app:ssel-details} and \cref{app:training}.

\paragraph{Entailment cones.}
\newsavebox{\coneA}
\newsavebox{\coneB}
\newlength{\coneH}
\begin{wrapfigure}[12]{r}{0.5\linewidth}
\centering
\captionsetup[subfigure]{position=top, justification=centering, font=small, skip=2pt}
\sbox{\coneA}{\includegraphics[height=1cm, trim=50 68 600 100, clip]{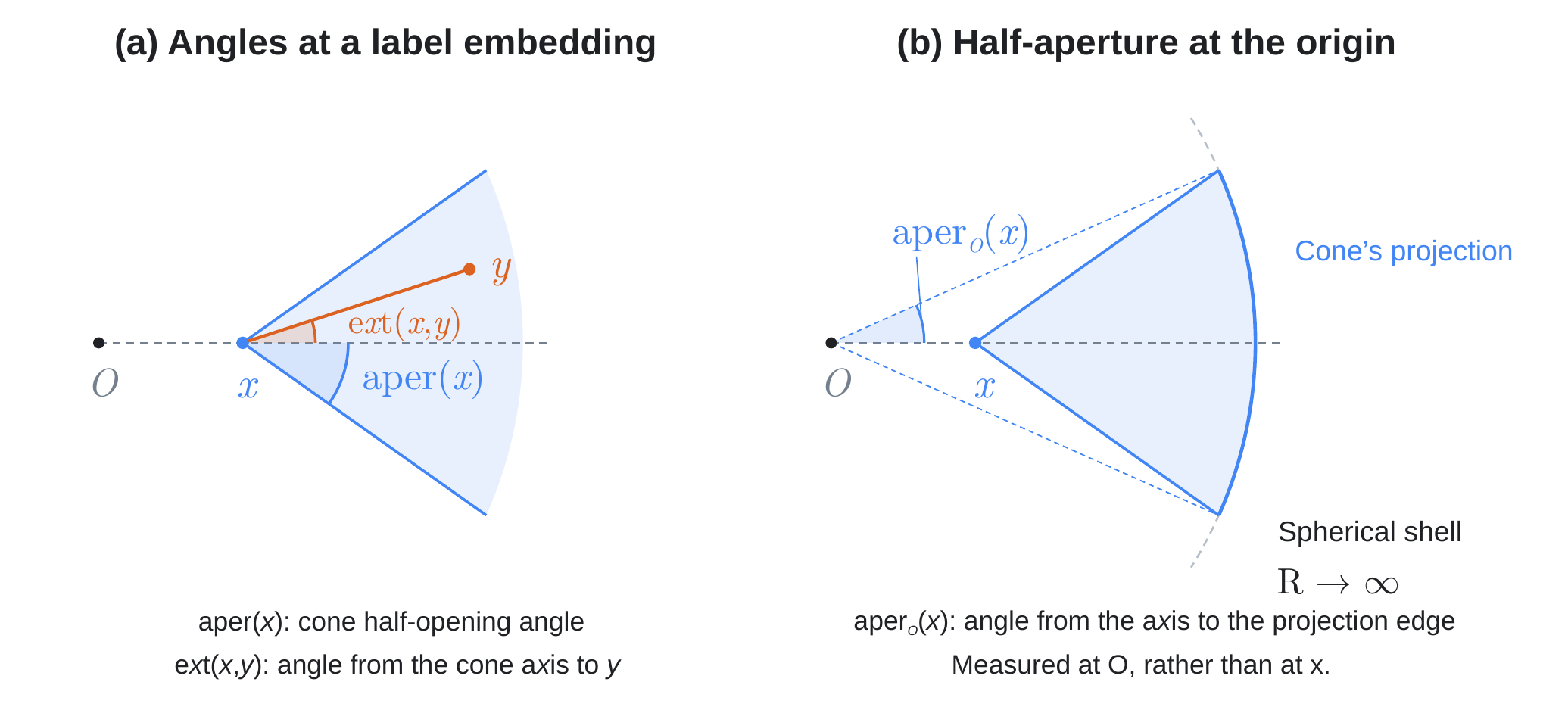}}%
\sbox{\coneB}{\includegraphics[height=1cm, trim=500 68 20 100, clip]{figures/assets/cone_angles_unified.pdf}}%
\setlength{\coneH}{\numexpr\dimexpr\linewidth-3mm\relax*\dimexpr1cm\relax/\dimexpr\wd\coneA+\wd\coneB\relax\relax sp}%
\sbox{\coneA}{\includegraphics[height=\coneH, trim=50 68 600 100, clip]{figures/assets/cone_angles_unified.pdf}}%
\sbox{\coneB}{\includegraphics[height=\coneH, trim=500 68 20 100, clip]{figures/assets/cone_angles_unified.pdf}}%
\begin{subfigure}[t]{\wd\coneA}
    \vspace{-1.1em}
    \centering
    \caption{Angles at $x$}
    \usebox{\coneA}
    \label{fig:cone_angles_x}
    \vspace{-1.1em}
\end{subfigure}%
\hfill
\begin{subfigure}[t]{\wd\coneB}
    \vspace{-1.1em}
    \centering
    \caption{Half-aperture at $O$}
    \usebox{\coneB}
    \label{fig:cone_angles_O}
    \vspace{-1.1em}
\end{subfigure}
\caption{
Angles at the label embedding and at the origin.
(a) The cone half-opening angle $\aper(x)$ and exterior angle $\ext(x,y)$ are measured at $x$.
(b) The half-aperture at the origin, $\aper_{O}(x)$, is measured at $O$.
}
\label{fig:cone_angles}
\end{wrapfigure}

Following MERU~\citep{desai2023hyperbolic}, we define a cone for each taxonomic label embedding.
Let $x_v$ denote the spatial coordinates of label $v$ in Lorentzian hyperbolic space, and let $s_v=\lVert x_v\rVert_2$.
For curvature $-k$, with $k>0$, the cone's half-opening angle is
\begin{equation}
\label{eq:aper}
\aper(x_v)
=
\arcsin\!\left(
\min\!\left\{1,\frac{2r_{\min}}{\sqrt{k}\,s_v}\right\}
\right).
\end{equation}
Here, $r_{\min}=0.1$ is a fixed parameter controlling the cone opening near the origin.
Label embeddings farther from the origin have narrower cones.
\citet{ganea2018entailmentcones} show that if both the parent and child embeddings are sufficiently far from the origin (specifically, $s_v \ge 2r_{\min}/\sqrt{k}$), then a child embedding inside the parent cone implies that the entire child cone also lies inside the parent cone, which means the cone relation is transitive.
For an embedding closer to the origin than this distance, the ratio inside the $\arcsin$ in \cref{eq:aper} exceeds $1$, so the aperture would be undefined.
The $\min\{1,\cdot\}$ caps this ratio at $1$, which keeps the aperture computable, but it does not move the embedding farther from the origin.
As a result, the guarantee above does not apply to such embeddings.
We therefore introduce a minimum-distance loss (\cref{app:ssel-details}) that pushes such label embeddings away from the origin, encouraging them to satisfy the distance condition for transitivity.
In the final \oursfull{} checkpoint, all label embeddings at all four ranks satisfy this distance condition.

\paragraph{Point entailment.}
Let $H=\{\text{Order--Family},\text{Family--Genus},\text{Genus--Species}\}$ contain the adjacent-rank relations.
For relation $\ell\in H$, let $P_\ell$ contain true parent--child pairs $(p_i,c_i)$ and $N_\ell$ contain mismatched pairs $(p_i,c_j)$, where $c_j$ is not a child of $p_i$.
The positive and negative losses are
\begin{equation}
\begin{aligned}
L_{\text{ent},\ell}^{+}
&=\frac{1}{|P_\ell|}\sum_{(p_i,c_i)\in P_\ell}
\max(0,\ext(p_i,c_i)-\aper(p_i)),\\
L_{\text{ent},\ell}^{-}
&=\frac{1}{|N_\ell|}\sum_{(p_i,c_j)\in N_\ell}
\max(0,\aper(p_i)-\ext(p_i,c_j)).
\end{aligned}
\end{equation}
The taxonomy point losses sum over these relations:
\begin{equation}
L_{\text{ent}}^{+}=\sum_{\ell\in H}L_{\text{ent},\ell}^{+},\qquad
L_{\text{ent}}^{-}=\sum_{\ell\in H}L_{\text{ent},\ell}^{-}.
\end{equation}
Each rank's $L_{\text{DNA},t}^{+}$ averages the same positive hinge over annotated DNA queries and their true labels; $L_{\text{DNA},t}^{-}$ averages the negative hinge over annotated queries and all other candidates at that rank.

\section{Taxonomy embedding structure construction}
\label{app:structure}

\paragraph{Direct taxonomy placement.}
Before training, we initialize the label embeddings from the taxonomy labels of the training split.
We start at the Order level, place the embedding directions around the origin to form a regular simplex, which makes them have equal angles between every pair of them.

For the fine-grained ranks, we arrange sibling embedding directions around the parent axis, with equal pairwise angles and the same angle to the parent axis.
Our implementation requires the embedding dimension to exceed the number of training-known children under each parent.
We use the weight to allocate the half-aperture at the origin $\aper_{O}$ and determine each cone's opening size, which indirectly determines the distance between the label embedding and the origin.
For example, for a label with no children, we assign a weight of one to it. For a label with children, its weight equals the sum of its children's weights.
With these weights, we can determine the ratio of the sibling cones' $\aper_{O}$ by taking the fourth root of the weights (for example, if two labels have weights 1 and 16, their $\aper_{O}$ ratio will be 1:2).
While holding this ratio, we use binary search to find the largest possible common scaling factor for each sibling group that hold for the full nesting and sibling cone separation constraints.

\section{Training and model details}
\label{app:training}
\paragraph{Architecture.}
The DNA branch uses a pretrained BarcodeBERT encoder~\citep{arias2023barcodebert} and transformed hidden-state mean pooling.
The DNA projection head is a two-layer MLP of dimensions $768\to1536\to768$ with a GELU activation.
Taxonomy labels are independent learnable embedding tables.

\paragraph{Training settings.}
\Cref{tab:training_settings} gives the settings for the 15-epoch \oursfull{} model reported in this paper.

\mypara{Curvature and feature scales.}
For our hyperbolic space, we use learnable curvature $-k$ with its value initialized to 1, and restricted to $[0.1,10]$ during training.
Before mapping vectors into this space, we multiply them by learnable
positive scales.
We use one scale for each of the four taxonomic ranks
and one for DNA embeddings.
These scales adjust the embeddings' radial positions and, for labels,
the opening angles of their cones.
These scales are initialized to 1.

\mypara{Minimum-distance threshold.}
Besides the embedding's radial position, the opening angle of each cone
also depends on a fixed parameter $r_{\min}$, which we set to 0.1.
At the same radial position, a larger $r_{\min}$ gives a wider cone.
Under the aperture formula above, the half-opening angle approaches
$90^\circ$ when the spatial-coordinate norm approaches
$2r_{\min}/\sqrt{k}=0.2/\sqrt{k}$.
To discourage such wide cones, we add a 10\% buffer and set the
minimum-distance threshold to $b(k)=0.22/\sqrt{k}$.
Below this threshold, the minimum-distance loss penalizes the squared
difference between the threshold and the norm.

\mypara{Loss weights.}
For both DNA--label and label--label entailment, we give the positive
and negative losses equal weights of 0.5 each.
We set the weight of the sibling-cone separation loss to 10,
and the weights of the minimum-distance, nesting, and allocation
losses to 1.
The total training loss is the sum of the DNA--label loss
and the taxonomy-structure loss.

\begin{table}[htbp]
\centering
\small
\setlength{\tabcolsep}{5pt}
\caption{Training settings for the 15-epoch \oursfull{} model. Loss weights use the notation of \cref{eq:structure}. The nesting margin and separation gap are relative ratios, not angles in degrees.}
\label{tab:training_settings}
\begin{tabular}{@{}p{0.37\linewidth}p{0.59\linewidth}@{}}
\toprule
Setting & Value \\
\midrule
Embedding dimension & 768 \\
Training budget & 15 epochs \\
Global batch size & 800 (200 per GPU on 4 GPUs) \\
Optimizer & AdamW; weight decay $0.01$ \\
Learning-rate schedule & OneCycle, cosine, updated every optimizer step; first 30\% of steps increase the learning rate \\
Peak learning rate & $8\times10^{-5}$ for all trained parameter groups \\
Curvature $-k$ & $k$ initialized to 1, learned in $[0.1,10]$ \\
Feature scales & Learned DNA and per-rank label scales; label scales initialized to 1 \\
DNA--label entailment & Positive / negative weights $0.5/0.5$; outer weight 1 \\
Label--label entailment & $\lambda_{\mathrm{ent}}^{+}=0.5$, $\lambda_{\mathrm{ent}}^{-}=0.5$ \\
Structural weights & $\lambda_{\mathrm{rad}}=1$, $\lambda_{\mathrm{nest}}=1$, $\lambda_{\mathrm{gap}}=10$, $\lambda_{\mathrm{alloc}}=1$ \\
Cone opening parameter & $r_{\min}=0.1$ \\
Minimum-distance penalty & Threshold $b(k)=2r_{\min}(1+0.1)/\sqrt{k}=0.22/\sqrt{k}$ \\
Relative nesting margin / separation gap & $m=0.05$ / $g=0.05$ \\
\bottomrule
\end{tabular}
\end{table}

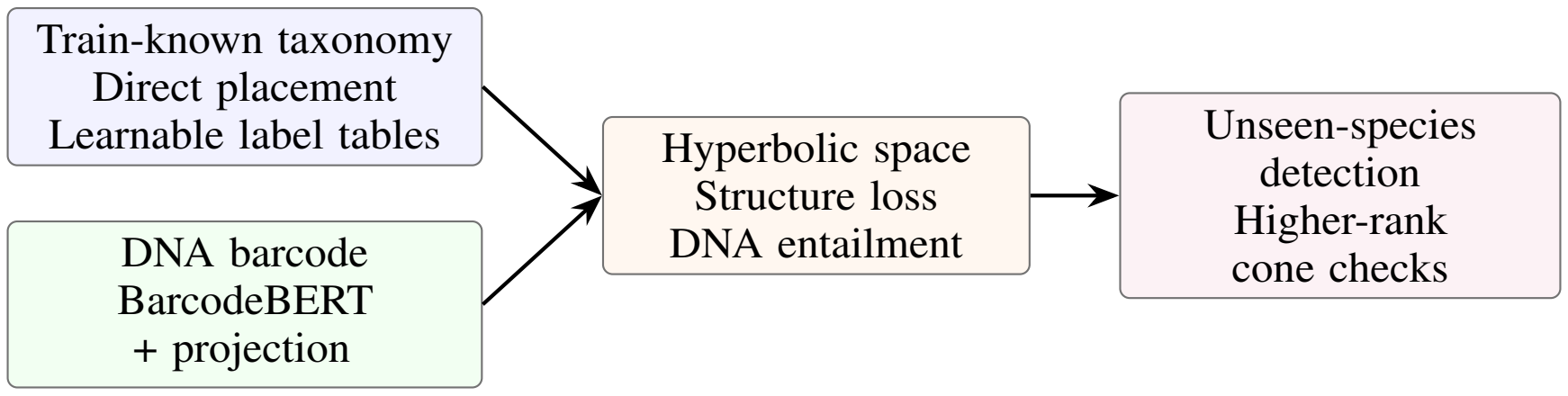
\begin{figure}[t]
\centering
\begin{tikzpicture}[>=Stealth,
  block/.style={draw=black!55,rounded corners=2pt,align=center,
    text width=3.25cm,minimum height=0.72cm,font=\small},
  every edge/.style={draw,->,thick}]
\node[block,fill=blue!5] (labels) at (0,0.8) {Train-known taxonomy\\Direct placement\\Learnable label tables};
\node[block,fill=green!5] (dna) at (0,-0.8) {DNA barcode\\BarcodeBERT + projection};
\node[block,fill=orange!6,text width=2.9cm] (shared) at (4.2,0) {Hyperbolic space\\Structure loss\\DNA entailment};
\node[block,fill=purple!5,text width=3.0cm] (decisions) at (8.05,0) {Unseen-species detection\\Higher-rank\\cone checks};
\path (labels.east) edge (shared.west);
\path (dna.east) edge (shared.west);
\path (shared.east) edge (decisions.west);
\end{tikzpicture}
\caption{Taxonomy--DNA alignment. Learned label cones and DNA embeddings share a hyperbolic space. At inference, cone checks use label cones rather than a specimen barcode key library.}
\label{fig:overview}
\end{figure}

\section{Ablations and additional experiments}
\label{app:additional_experiments}
\begin{table}[t]
\centering
\small
\caption{DNA-to-label cone metrics (\%) on BIOSCAN-5M seen and unseen test sets: in-cone (inside the correct label cone) and wrong-cone (inside at least one incorrect label cone).  Unseen-species in-cone rates are omitted because these labels have no trained embeddings.}
\label{tab:dna_to_label_cone_rates}
\begin{tabular}{lllrrrr}
\toprule
Split & Metric & Method & Order & Family & Genus & Species \\
\midrule
Seen & In-Cone $\uparrow$ & EL & 99.55 & 95.25 & 99.99 & 100.00 \\
 & & \oursbasic & 99.97 & 99.89 & 99.65 & 98.04 \\
 & & \elcl & 95.21 & 95.10 & 79.26 & 72.38 \\
 & & \oursfull & 99.94 & 99.55 & 98.23 & 90.89 \\
\cmidrule(l){2-7}
 & Wrong $\downarrow$ & EL & 100.00 & 100.00 & 100.00 & 100.00 \\
 & & \oursbasic & 100.00 & 100.00 & 100.00 & 100.00 \\
 & & \elcl & 0.00 & 1.38 & 0.84 & 1.12 \\
 & & \oursfull & 0.03 & 0.05 & 10.67 & 0.65 \\
\midrule
Unseen & In-Cone $\uparrow$ & EL & 100.00 & 96.07 & 99.87 & -- \\
 & & \oursbasic & 100.00 & 99.73 & 99.24 & -- \\
 & & \elcl & 91.38 & 87.21 & 57.97 & -- \\
 & & \oursfull & 99.97 & 97.11 & 68.57 & -- \\
\cmidrule(l){2-7}
 & Wrong $\downarrow$ & EL & 100.00 & 100.00 & 100.00 & 100.00 \\
 & & \oursbasic & 100.00 & 100.00 & 100.00 & 100.00 \\
 & & \elcl & 0.00 & 0.13 & 4.93 & 15.27 \\
 & & \oursfull & 0.00 & 0.52 & 11.50 & 15.38 \\
\bottomrule
\end{tabular}
\end{table}

\subsection{DNA-to-label cone check}
\label{app:additional_structure}
We report the DNA-to-label cone metrics for seen and unseen samples in~\cref{tab:dna_to_label_cone_rates}.
For seen species, EL and \oursbasic showed high species in-cone rates, but both had 100\% wrong rates, indicating that DNA embeddings also fell into incorrect species cones. In contrast, \oursfull showed a species in-cone rate of 90.89\% and a wrong rate of 0.65\%.
For seen samples, \elcl had low wrong rates at all ranks (at most 1.38\%), but only 72.38\% of them lie inside their correct species cone, so many seen samples fall outside all species cones and are flagged as novel.

For unseen samples, \oursfull reduced the genus wrong rate from 100\% in \oursbasic to 11.50\%, but the in-cone rate also decreased from 99.24\% to 68.57\%. \oursfull reduces the wrong-cone rate, but more unseen-species samples fall outside their correct genus cones.
\elcl had a lower unseen-genus wrong rate than \oursfull (4.93\% vs.\ 11.50\%), but also a lower in-cone rate (57.97\% vs.\ 68.57\%).

\FloatBarrier
\subsection{Novelty detector}
\label{app:additional-novelty-detector}

We detect a sample as being a member of a novel species (a species not seen during training) if its DNA embedding falls outside all species-level cones from the trained embedding model.

\begin{table}[th]
\centering
\small
\caption{Precision (P), recall (R) and F1-score for seen/unseen detection on 39,373 seen and 7,887 unseen samples from BIOSCAN-5M test splits. A sample is classified as unseen when its DNA embedding lies outside all seen species entailment cones; otherwise, it is classified as seen.}
\label{tab:unseen_species_detection}
\begin{tabular}{lrrrrrr}
\toprule
& \multicolumn{3}{c}{Seen} & \multicolumn{3}{c}{Unseen} \\
\cmidrule(lr){2-4}\cmidrule(lr){5-7}
Method & P & R & F1 & P & R & F1 \\
\midrule
EL & 83.31 & 100.00 & 90.90 & -- & 0.00 & 0.00 \\
\oursbasic & 83.31 & 100.00 & 90.90 & -- & 0.00 & 0.00 \\
\elcl & 95.96 & 72.66 & 82.70 & 38.30 & 84.73 & 52.76 \\
\oursfull & 96.73 & 91.20 & 93.89 & 65.83 & 84.62 & 74.05 \\
\bottomrule
\end{tabular}
\end{table}

In \cref{tab:unseen_species_detection}, we report the precision (P), recall (R) and  F1-score (F1) of our model on seen/unseen detection.
Both EL and \oursbasic failed to detect any unseen species samples, as all samples fell within at least one species cone (often falling into multiple species cones), resulting in 0 recall and F1-score for unseen. \oursfull achieves 93.89 and 74.05 F1-score on seen and unseen detections. The unseen recall is 84.62\%, indicating that \oursfull can detect most of the unseen species samples. The precision is 65.83\%, which means a certain number of samples from seen species were incorrectly classified as unseen.
\elcl detects a similar share of unseen samples (84.73\% recall), but its unseen precision is only 38.30\%, giving an unseen F1-score of 52.76 compared with 74.05 for \oursfull.

\FloatBarrier
\subsection{Training strategies}
\label{app:training_strategies}
All three models are trained for 15 epochs.
The variant without direct placement uses the same
allocation reference targets.

\begin{table}[th]
\centering
\small
\caption{Comparison of training strategies on the BIOSCAN-5M test splits: joint training with or without direct placement,
and training only the DNA branch with frozen labels after
direct placement.
We report micro top-1 DNA-to-label retrieval accuracy for the seen split at the species rank and the unseen split at the genus rank, and recall for seen/unseen detection.}
\label{tab:training_strategies}
\begin{tabular}{lrrrr}
\toprule
& \multicolumn{2}{c}{Micro accuracy (\%)}
& \multicolumn{2}{c}{Recall (\%)} \\
\cmidrule(lr){2-3}\cmidrule(lr){4-5}
Training strategy
& \shortstack{Seen species\, $\uparrow$}
& \shortstack{Unseen genus\, $\uparrow$}
& Seen $\uparrow$ & Unseen $\uparrow$ \\
\midrule
\oursfull & \best{98.07} & 73.09 & \best{91.20} & 84.62 \\
Without direct placement & 91.18 & \best{74.96} & 39.57 & \best{99.64} \\
Frozen label embeddings & 72.14 & 66.08 & 24.15 & 97.30 \\
\bottomrule
\end{tabular}
\end{table}

As shown in \cref{tab:training_strategies}, removing direct placement and freezing label embeddings reduces seen species micro-accuracy to 91.18\% and 72.14\%.
Both variants achieve higher unseen-species recall, but
seen-species recall drops to 39.57\% and 24.15\%, compared
with 91.20\% for \oursfull.
This indicates that many more seen samples are incorrectly
classified as unseen.
Without direct placement, genus micro accuracy on unseen-species samples is slightly higher (74.96\% versus 73.09\%).

\FloatBarrier
\subsection{Individual structural losses}
\label{app:single_loss_ablation}
We conduct additional ablations to examine the effects of the nesting, sibling-cone separation, and allocation losses.
We add each loss individually to \oursbasic with the minimum-distance loss enabled to discourage label embeddings from getting too close to the origin and forming overly wide cones.
We compare these variants with \oursfull, which enables all the losses.
All four models use the same direct placement and 15 epochs of joint DNA--taxonomy training.
\Cref{tab:single_loss_label_structure,tab:single_loss_performance} report the label structure metrics and DNA classification and seen/unseen detection results.

\begingroup
\setlength{\intextsep}{4pt plus 1pt minus 1pt}
\captionsetup{skip=3pt}
\begin{table}[htbp]
\centering
\small
\setlength{\tabcolsep}{4pt}
\caption{Label structure metrics (\%) for individual structural-loss ablations on BIOSCAN-5M training-known labels. In-Cone: children inside their correct parent cone. Wrong: children inside at least one incorrect parent cone. Overlap: labels whose cones overlap with at least one other cone at the same rank. The three \oursbasic variants retain the minimum-distance loss.}
\label{tab:single_loss_label_structure}
\begin{adjustbox}{max width=\linewidth}
\begin{tabular}{@{}l*{9}{r}@{}}
\toprule
& \multicolumn{3}{c}{Order $\ni$ Family}
& \multicolumn{3}{c}{Family $\ni$ Genus}
& \multicolumn{3}{c}{Genus $\ni$ Species} \\
\cmidrule(lr){2-4}\cmidrule(lr){5-7}\cmidrule(lr){8-10}
Method
& In-Cone$\uparrow$ & Wrong$\downarrow$ & Overlap$\downarrow$
& In-Cone$\uparrow$ & Wrong$\downarrow$ & Overlap$\downarrow$
& In-Cone$\uparrow$ & Wrong$\downarrow$ & Overlap$\downarrow$ \\
\midrule
\oursbasic
& \second{99.89} & \best{0.00} & \second{100.00}
& \second{99.09} & \second{0.13} & \second{100.00}
& \second{97.36} & 8.95 & \second{100.00} \\
\oursbasic{} + min-dist
& \second{99.78} & \best{0.00} & \second{100.00}
& \second{99.49} & 0.98 & \second{99.97}
& \second{99.46} & 5.34 & \second{99.96} \\
\oursbasic{} + min-dist + nesting
& \best{100.00} & \best{0.00} & 100.00 & \best{100.00} & 9.52 & 99.99 & \best{100.00} & 13.35 & 100.00 \\
\oursbasic{} + min-dist + separation
& \best{100.00} & \best{0.00} & \best{0.00} & 99.02 & \best{0.00} & \best{1.77} & 93.53 & \best{0.02} & \best{0.82} \\
\oursbasic{} + min-dist + allocation
& \best{100.00} & 0.11 & 92.47 & 98.78 & 1.72 & 98.97 & 97.35 & 10.81 & 99.41 \\
\oursfull
& \best{100.00} & \best{0.00} & \best{0.00} & \runnerupp{99.99} & \best{0.00} & \runnerupp{3.24} & \runnerupp{99.98} & \runnerupp{0.38} & \runnerupp{2.61} \\
\bottomrule
\end{tabular}
\end{adjustbox}
\end{table}

\begin{table}[htbp]
\centering
\small
\setlength{\tabcolsep}{4pt}
\caption{Classification and novel-species detection (\%) for individual structural-loss ablations on BIOSCAN-5M test splits. Order--Species: micro top-1 DNA-to-label retrieval accuracy using exterior angle. \textit{Kept}: seen-species recall. \textit{Novel}: unseen-species recall. A DNA embedding is predicted unseen when it lies outside all training-known species cones. The three \oursbasic variants retain the minimum-distance loss.}
\label{tab:single_loss_performance}
\begin{adjustbox}{max width=\linewidth}
\begin{tabular}{@{}l*{9}{r}@{}}
\toprule
& \multicolumn{5}{c}{Seen species} & \multicolumn{4}{c}{Unseen species} \\
\cmidrule(lr){2-6}\cmidrule(lr){7-10}
Method & Order & Family & Genus & Species & \textit{Kept}
& Order & Family & Genus & \textit{Novel} \\
\midrule
\oursbasic
& 0.00 & 0.00 & 0.00 & 0.01 & \best{100.00} & {0.00} & 0.00 & 0.00 & {0.00} \\
\oursbasic + min-dist & {99.26} & {76.11} & {8.81}  & 0.67          & \best{100.00} & {99.49} & {81.56} & {4.53}  & 0.00         \\
\oursbasic{} + min-dist + nesting
& 99.74 & 81.04 & 18.76 & 1.09 & \runnerupp{99.99} & \best{100.00} & 90.10 & 6.15 & 0.22 \\
\oursbasic{} + min-dist + separation
& \best{99.97} & \runnerupp{99.72} & \best{98.26} & \best{98.64} & 94.52 & \best{100.00} & \best{97.76} & \best{75.03} & \best{86.07} \\
\oursbasic{} + min-dist + allocation
& 50.33 & 23.45 & 4.66 & 3.11 & 99.93 & 77.91 & 29.24 & 3.61 & 0.09 \\
\oursfull
& \best{99.97} & \best{99.78} & \runnerupp{97.17} & \runnerupp{98.07} & {91.20} & \best{100.00} & \runnerupp{97.39} & \runnerupp{73.09} & \runnerupp{84.62} \\
\bottomrule
\end{tabular}
\end{adjustbox}
\end{table}

\endgroup

Adding nesting gives 100\% parent--child In-Cone rates at all three rank pairs, but cone overlap remains nearly 100\%.
Adding allocation also leaves high overlap across ranks (92.47--99.41\%).
Adding separation reduces species-rank overlap to 0.82\%, below the 2.61\% of \oursfull, but its Species-to-Genus In-Cone rate is lower (93.53\% versus 99.98\%).

The separation variant also gives higher seen-species and unseen-genus retrieval accuracy than \oursfull (98.64\% versus 98.07\%, and 75.03\% versus 73.09\%).
It achieves higher recall for both seen and unseen detection.
In contrast, the nesting and allocation variants have low species retrieval accuracy and detect fewer than 0.3\% of unseen-species samples.
In these experiments, separation gives low overlap and strong DNA retrieval and detection results, while \oursfull better preserves parent--child relations.

\end{document}